\pdfoutput=1
\documentclass[11pt]{article}

\usepackage[preprint]{acl}

\usepackage{times}
\usepackage{latexsym}
\usepackage{amsmath}
\usepackage{amssymb}
\usepackage{booktabs}

\usepackage[T1]{fontenc}

\usepackage[utf8]{inputenc}

\usepackage{microtype}

\usepackage{inconsolata}

\usepackage{graphicx}

\usepackage{tikz}
\usetikzlibrary{positioning, arrows.meta, shapes.geometric, shapes.callouts, fit, backgrounds, calc}
\usepackage[table]{xcolor}
\usepackage{arydshln}
\usepackage{fontawesome5}
\usepackage{pifont}
\definecolor{qbg}{HTML}{E8F0FB}
\definecolor{qbd}{HTML}{6F95C9}
\definecolor{obg}{HTML}{F1F2F4}
\definecolor{obd}{HTML}{8B8F95}
\definecolor{pbg}{HTML}{FFF1E0}
\definecolor{pbd}{HTML}{D97A2A}
\definecolor{okgreen}{HTML}{2E8B57}
\definecolor{warnamber}{HTML}{B36B00}
\definecolor{outhead}{HTML}{E08A40}
\definecolor{outbg}{HTML}{FFF1DE}
\definecolor{outfg}{HTML}{7A3C0E}
\definecolor{prchead}{HTML}{3A8A57}
\definecolor{prcbg}{HTML}{E5F2EA}
\definecolor{prcfg}{HTML}{1A4D2C}
\definecolor{qhead}{HTML}{3B6FB0}
\definecolor{qfg}{HTML}{2A4A73}
\definecolor{rmred}{HTML}{C32E2E}
\definecolor{rmblue}{HTML}{1F4F9B}
\definecolor{rmorange}{HTML}{C76A20}
\definecolor{rmpurple}{HTML}{7B3F8C}
\definecolor{hlred}{HTML}{FBDADA}
\definecolor{hlblue}{HTML}{DCE7FA}

\usepackage{fancyvrb}
\usepackage[breakable,skins]{tcolorbox}
\newtcolorbox{appbox}[1][]{
  breakable,
  enhanced,
  colback=gray!4,
  colframe=gray!55,
  coltitle=black,
  fonttitle=\bfseries\small,
  arc=2pt,
  boxrule=0.5pt,
  left=5pt, right=5pt, top=4pt, bottom=4pt,
  #1
}

\title{Rethinking Rubric-Based Reinforcement Learning through Process Supervision}

\author{Ke Fang, Jiale Zhao, Lu Cheng \\
  The Pennsylvania State University \\
  \texttt{kbf5519@psu.edu}}

\defcitealias{rubichub2026}{RubricHub}
\defcitealias{qwen3}{Qwen3}

\begin{document}
\maketitle
\begin{abstract}
Reinforcement learning with rubric-based rewards is widely used to post-train large language models (LLMs) on tasks without verifiable answers. However, outcome-level rewards can encourage reward hacking, leading to unnecessarily long and heavily structured responses even when rubrics contain few formatting criteria. We propose a \textbf{process-level rubric reward} that segments responses, matches segments to query-specific step rubrics, and evaluates them alongside an overall response rubric. Experiments with Qwen3-4B show that rubric content primarily determines accuracy, while reward granularity controls response length. Our approach reduces response length by 38\% and 56\% across two backbones on an open-ended benchmark, without statistically significant changes in accuracy or degradation on closed-form benchmarks. These findings demonstrate that process-level rewards can mitigate response inflation while preserving task performance. Code is available at \url{https://anonymous.4open.science/r/process-rubric-rewards}.
\end{abstract}

\section{Introduction}

Reinforcement learning with verifiable rewards (RLVR) has driven substantial progress in domains with checkable ground truth, such as mathematics and code generation \citep{lightman2023letsverify,deepseekr1}. Many practical tasks, however, lack exact answers, including open-ended writing, medical question answering, and complex instruction following. Recent work addresses such settings using rubric-based RL \citep{rubichub2026,rar2025,rubicon2025,advancedif2025}, where an LLM judge evaluates responses against a rubric of criteria and converts these judgments into reward signals. This framework is emerging as a standard approach for non-verifiable post-training.

Despite its success, rubric-based RL primarily relies on outcome-level rewards that evaluate final responses against checklists of desired criteria. While simple and scalable, this approach can encourage \textbf{reward hacking}: models may produce increasingly verbose and heavily structured responses to satisfy more criteria without proportional gains in quality. Recent work has documented response inflation under rubric-based RL \citep{mahmoud2026hacking}, and we observe a similar pattern: outcome-only rubric RL increases response length by nearly $4\times$ on a medical benchmark. Similar length biases have been reported in RLHF \citep{singhal2023longer,shen2023looselips}, but rubric-based RL introduces a distinct concern because the incentives arise directly from the reward specification. A natural solution is to remove surface-level and formatting criteria from the rubrics. However, we find that even cleaned rubrics produce similarly inflated responses, suggesting that \textbf{reward granularity, not just rubric content, contributes to response inflation}. This raises a central question: \textbf{Can rubric-based rewards evaluate individual steps rather than only the final response?}

Process supervision offers a promising alternative by evaluating intermediate steps instead of final outcomes \citep{lightman2023letsverify,wang2024mathshepherd}. Existing process reward models (PRMs) have demonstrated strong performance in mathematics and code generation, where intermediate steps can be verified using external signals such as verifiers, MCTS rollouts, or curated knowledge bases \citep{lightman2023letsverify,wang2024mathshepherd,luo2024omegaprm,genprm2026}. However, extending process supervision to tasks without verifiable answers is challenging because step-level ground truth is unavailable. Recent approaches incorporate step-level rubrics, but typically assume explicitly structured reasoning steps or access to reference answers \citep{srar2026,rrm2025,rlcer2026}.

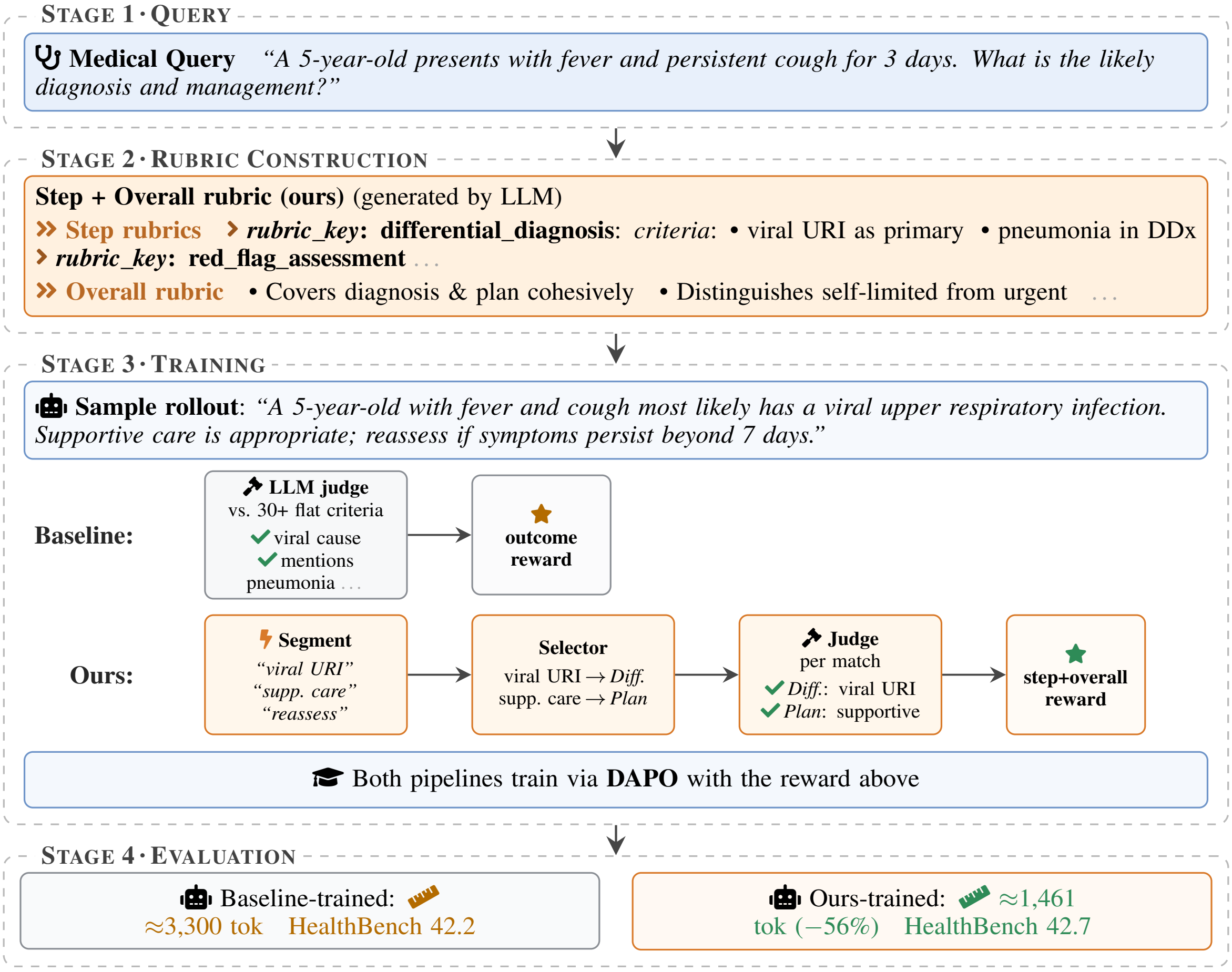
\begin{figure*}[!t]
\centering
\begin{tikzpicture}[
    every node/.style={font=\small},
    box/.style={rectangle, rounded corners=3pt, draw, thick, align=left, inner sep=4pt, line width=0.6pt},
    querystyle/.style={box, fill=qbg, draw=qbd, text width=14.6cm, minimum height=0.7cm, font=\footnotesize, align=left},
    rubricP/.style={box, fill=pbg, draw=pbd, text width=14.6cm, font=\footnotesize, align=left},
    rolloutbox/.style={box, fill=qbg!40, draw=qbd, text width=14.6cm, minimum height=0.7cm, font=\footnotesize, align=left},
    scoreO/.style={box, fill=obg!55, draw=obd, text width=7cm, minimum height=3.5cm, font=\footnotesize, align=left, inner sep=4pt},
    scoreP/.style={box, fill=pbg!60, draw=pbd, text width=7cm, minimum height=3.5cm, font=\footnotesize, align=left, inner sep=4pt},
    pipeBoxO/.style={box, fill=obg!55, draw=obd, text width=2.4cm, minimum height=1.5cm, font=\scriptsize, align=center, inner sep=2pt},
    pipeBoxP/.style={box, fill=pbg!60, draw=pbd, text width=2.4cm, minimum height=1.5cm, font=\scriptsize, align=center, inner sep=2pt},
    pipeRewardO/.style={box, fill=obg!30, draw=obd, text width=1.6cm, minimum height=1.5cm, font=\scriptsize\bfseries, align=center, inner sep=2pt},
    pipeRewardP/.style={box, fill=pbg!30, draw=pbd, text width=1.6cm, minimum height=1.5cm, font=\scriptsize\bfseries, align=center, inner sep=2pt},
    pipeArr/.style={-{Stealth[length=2mm, width=2mm]}, line width=0.7pt, gray!55!black},
    pipeLabel/.style={font=\footnotesize\bfseries, color=gray!30!black, align=right, text width=1.2cm},
    trainsumbox/.style={box, fill=qbg!50, draw=qbd, text width=14.6cm, minimum height=0.7cm, font=\footnotesize, align=center},
    evalO/.style={box, fill=obg!40, draw=obd, text width=7cm, minimum height=0.7cm, font=\footnotesize, align=center, inner sep=4pt},
    evalP/.style={box, fill=pbg!40, draw=pbd, text width=7cm, minimum height=0.7cm, font=\footnotesize, align=center, inner sep=4pt},
    stagebox/.style={draw=gray!55, dashed, line width=0.6pt, rounded corners=4pt, inner sep=2mm, minimum width=15.4cm},
    stagelabel/.style={font=\bfseries\footnotesize, color=gray!50!black, fill=white, inner sep=2pt, inner ysep=1pt},
    arr/.style={-{Stealth[length=2.4mm, width=2.4mm]}, line width=0.8pt, gray!55!black}
]

\node[querystyle] (q) at (0,0) {%
    \faStethoscope\ \textbf{Medical Query}\quad\itshape ``A 5-year-old presents with fever and persistent cough for 3 days. What is the likely diagnosis and management?''};

\node[rubricP, below=8mm of q.south] (pR) {%
    \textbf{Step + Overall rubric (ours)}\ \textnormal{\footnotesize(generated by LLM)}\\[2pt]
    \textcolor{pbd!85!black}{\textbf{\faAngleDoubleRight\ Step rubrics}}\quad
    \textcolor{pbd!70!black}{\faAngleRight}\ \textbf{\textit{rubric\_key}: differential\_diagnosis}:
    \textit{criteria}: \textbullet\ viral URI as primary~~\textbullet\ pneumonia in DDx\quad
    \textcolor{pbd!70!black}{\faAngleRight}\ \textbf{\textit{rubric\_key}: red\_flag\_assessment} \textcolor{gray!70}{\itshape\ldots}\\[2pt]
    \textcolor{pbd!85!black}{\textbf{\faAngleDoubleRight\ Overall rubric}}\quad
    \textbullet\ Covers diagnosis \& plan cohesively\quad
    \textbullet\ Distinguishes self-limited from urgent\quad
    \textcolor{gray!70}{\itshape\ldots}};

\node[rolloutbox, below=8mm of pR.south] (rollout) {%
    \faRobot\ \textbf{Sample rollout}:\ \itshape``A 5-year-old with fever and cough most likely has a viral upper respiratory infection. Supportive care is appropriate; reassess if symptoms persist beyond 7 days.''};

\node[pipeLabel, below=7mm of rollout.south west, anchor=north west] (oLabel) {Baseline:};
\node[pipeBoxO, right=8mm of oLabel] (oJudge) {%
    \faGavel\ \textbf{LLM judge}\\
    vs.\ 30+ flat criteria\\[2pt]
    \textcolor{okgreen}{\faCheck}\,viral cause\\
    \textcolor{okgreen}{\faCheck}\,mentions pneumonia \textcolor{gray!70}{\itshape\ldots}};
\node[pipeRewardO, right=8mm of oJudge] (oRew) {%
    \textcolor{warnamber}{\faStar}\\
    outcome\\reward};
\draw[pipeArr] (oJudge) -- (oRew);

\node[pipeLabel, anchor=north west] (pLabel) at ([yshift=-7mm]oLabel.west |- oJudge.south) {Ours:};
\node[pipeBoxP, right=8mm of pLabel] (pSeg) {%
    \textcolor{pbd}{\faBolt}\ \textbf{Segment}\\[2pt]
    \textit{``viral URI''}\\
    \textit{``supp.\ care''}\\
    \textit{``reassess''}};
\node[pipeBoxP, right=8mm of pSeg] (pSel) {%
    \textbf{Selector}\\[2pt]
    viral URI\,$\to$\,\textit{Diff.}\\
    supp.\ care\,$\to$\,\textit{Plan}};
\node[pipeBoxP, right=8mm of pSel] (pJudge) {%
    \faGavel\ \textbf{Judge}\\
    per match\\[2pt]
    \textcolor{okgreen}{\faCheck}\,\textit{Diff.}: viral URI\\
    \textcolor{okgreen}{\faCheck}\,\textit{Plan}: supportive};
\node[pipeRewardP, right=8mm of pJudge] (pRew) {%
    \textcolor{okgreen}{\faStar}\\
    step+overall\\reward};
\draw[pipeArr] (pSeg) -- (pSel);
\draw[pipeArr] (pSel) -- (pJudge);
\draw[pipeArr] (pJudge) -- (pRew);

\node[trainsumbox, anchor=north] (trainsum) at ([yshift=-2mm]rollout.south |- pSeg.south) {%
    \faGraduationCap\ Both pipelines train via \textbf{DAPO} with the reward above};

\node[evalO, below=8mm of trainsum.south, anchor=north, xshift=-3.85cm] (evalO) {%
    \faRobot\ Baseline-trained: \textcolor{warnamber}{\faRuler\ $\approx$3{,}300 tok}\quad\textcolor{warnamber}{HealthBench 42.2}};

\node[evalP, below=8mm of trainsum.south, anchor=north, xshift=3.85cm] (evalP) {%
    \faRobot\ Ours-trained: \textcolor{okgreen}{\faRuler\ $\approx$1{,}461 tok ($-$56\%)}\quad\textcolor{okgreen}{HealthBench 42.7}};

\node[stagebox, fit=(q)] (s1) {};
\node[stagelabel, anchor=west] at ([xshift=4mm]s1.north west) {\textsc{Stage 1\,\textperiodcentered\,Query}};

\node[stagebox, fit=(pR)] (s2) {};
\node[stagelabel, anchor=west] at ([xshift=4mm]s2.north west) {\textsc{Stage 2\,\textperiodcentered\,Rubric Construction}};

\node[stagebox, fit=(rollout)(oLabel)(oJudge)(oRew)(pLabel)(pSeg)(pSel)(pJudge)(pRew)(trainsum)] (s3) {};
\node[stagelabel, anchor=west] at ([xshift=4mm]s3.north west) {\textsc{Stage 3\,\textperiodcentered\,Training}};

\node[stagebox, fit=(evalO)(evalP)] (s4) {};
\node[stagelabel, anchor=west] at ([xshift=4mm]s4.north west) {\textsc{Stage 4\,\textperiodcentered\,Evaluation}};

\draw[arr] (s1.south) -- (s2.north);
\draw[arr] (s2.south) -- (s3.north);
\draw[arr] (s3.south) -- (s4.north);

\end{tikzpicture}
\caption{Four-stage pipeline comparing outcome-only and process + overall rubric rewards. Stage 4 reports HealthBench results from Qwen3-4B-Instruct-2507.}
\label{fig:overview}
\end{figure*}

We address this challenge by introducing \textbf{a process-level rubric reward for free-form responses} that evaluates intermediate steps without requiring predefined step formats, reference answers, or step-level annotations. Our method identifies candidate segment boundaries using token-entropy peaks, aligns them with nearby sentence or paragraph breaks, and uses an LLM selector to match each segment with query-specific step rubrics. An LLM judge then evaluates the matched pairs, while an overall rubric preserves response-level evaluation (Figure~\ref{fig:overview}). This design maintains the flexibility of rubric-based rewards while providing more localized feedback.

We evaluate our approach using Qwen3-4B \cite{qwen3} models on an open-ended benchmark and four closed-form benchmarks. Our experiments disentangle the effects of rubric content and reward granularity: cleaning the rubric improves accuracy, while process-level evaluation reduces response length. For example, adding process-level rewards to a cleaned overall rubric reduces average response length from 3,066 to 1,461 tokens.

Our main contributions are:
\begin{itemize}
    \item We introduce \textbf{a process-level rubric reward for free-form responses}, integrating entropy-guided response segmentation, LLM-based rubric routing, and step-level evaluation without requiring reference answers or step-level annotations.

    \item Across two Qwen3-4B checkpoints, our method reduces response length on HealthBench by \textbf{38\% and 56\%} relative to outcome-only rubric RL, without statistically significant changes in accuracy or degradation on closed-form benchmarks.

    \item Through controlled ablations, we demonstrate that \textbf{rubric content and reward granularity serve distinct roles}: rubric content primarily affects accuracy, while process-level evaluation mitigates response inflation.
\end{itemize}
\section{Related Work}
\label{sec:related}

\paragraph{Rubric-based RL post-training.}
Recent work uses LLM-judged rubrics as reward signals for RL on tasks without verifiable answers. \emph{Rubrics as Rewards} \citep{rar2025} introduces 7--20 weighted rubrics per question and reports substantial gains over Likert baselines on HealthBench. \emph{Rubicon} \citep{rubicon2025} scales rubric RL to a 30B-A3B MoE backbone using over 10K rubrics collected from human experts, LLMs, and human-LLM collaboration. \citet{advancedif2025} propose RIFL, an instruction-following RL pipeline built on a fine-tuned rubric verifier, alongside the AdvancedIF benchmark. RubricHub \citep{rubichub2026} contributes a large-scale dataset of approximately 110K question-rubric pairs across multiple domains and a corresponding RL recipe. All these methods rely on outcome-level rubrics that evaluate the whole response against a flat checklist of criteria, as do recent medical systems that improve how such rubrics are built and scored \citep{orbit2025,conrubmed2026}. Several recent works extend rubric rewards to the process level. SRaR \citep{srar2026} attributes rubric items to specific reasoning steps with an LLM judge, RRM \citep{rrm2025} scores whole reasoning trajectories against per-problem process rubrics, and RLCER \citep{rlcer2026} lets the policy propose and evolve rubrics for its own chain of thought. These methods build on verifiable reasoning tasks, where steps follow an explicit format and can be checked against a correctness anchor. AdaRubric \citep{adarubric2026} and SWE-TRACE \citep{swetrace2026} score agent trajectories step by step with task-specific rubrics, and FaithMed \citep{faithmed2026} rewards each action of a medical search agent against a fixed set of evidence-based medicine dimensions. Our setting differs in that responses are free-form text with no step format and no correctness signal: we generate step rubrics for each query, recover steps by segmentation, and let an LLM route each segment to the rubrics it addresses.

\paragraph{Process reward models.}
PRMs decompose multi-step reasoning into intermediate steps and assign a reward to each step \citep{lightman2023letsverify}. Recent work scales step supervision without human annotation through MCTS rollouts \citep{wang2024mathshepherd,luo2024omegaprm} and generative reasoning with code verification \citep{genprm2026}, and extends PRMs to medical reasoning via retrieval-augmented verification against clinical guidelines \citep{medprm2025}. All of these still derive the per-step signal from an external correctness anchor (a formal verifier, MCTS-derived agreement, or a curated knowledge base), and are typically used as inference-time verifiers or rerankers. Several methods also place step boundaries at high-entropy tokens \citep{eduprm2025,prpo2026,shape2026,grpovps2026}, scoring the resulting segments with a trained math PRM, Monte Carlo rollouts, or the probability of a reference answer. We adopt entropy as a source of candidate boundaries but score segments with LLM-generated, query-specific rubrics, which requires no reference answer, no external knowledge base, and no rollout-based labels.

\paragraph{Reward hacking and length bias.}
Policies trained against an imperfect reward can exploit it rather than improve at the underlying task, a phenomenon known as \emph{reward hacking} \citep{skalse2022defining,gao2023scaling}. In language model RLHF, the most persistent manifestation is length bias: reward models systematically prefer longer responses regardless of quality \citep{singhal2023longer,shen2023looselips}. Existing mitigations include length-penalty regularizers \citep{shen2023looselips}, reward-head disentanglement that separates length from quality signals \citep{chen2024odin}, and length-controlled preference learning \citep{rafailov2023dpo,park2024disentangling}. Closely related, LLM-as-judge evaluators themselves favor verbose and well-formatted responses, propagating these biases into any reward signal derived from them \citep{dubois2024lc,hosking2024human}. Rubric-based rewards show a related pattern. \citet{mahmoud2026hacking} find that rubric RL on medical data raises completeness and presence-based criteria while conciseness and factual correctness decline, and \citet{conrubmed2026} note that longer answers can collect more positive credit under checklist scoring. Proposed remedies revise rubrics during training \citep{care2026,amaris2026}, randomly drop criteria \citep{rubricdropout2026}, change the scoring rule \citep{conrubmed2026}, or penalize length \citep{rubichub2026}. Our approach is complementary: it keeps the rubric fixed during training and changes the granularity at which its criteria are applied.

\section{Method}
\label{sec:method}

We present \emph{a process-level rubric reward}, a reward function that combines per-step LLM-judged step rubrics with a consolidated overall rubric. Figure~\ref{fig:overview} illustrates the design. 

\subsection{Problem Setup}
\label{sec:problem-setup}

We consider RL post-training on tasks without verifiable ground truth: each query $q$ is paired with a rubric, a policy $\pi_\theta$ generates a response $y$, and a scalar reward $r(q, y, \text{rubric})$ is fed to a policy-gradient algorithm.

A rubric is a set of $N$ criteria $\{c_n\}_{n=1}^{N}$, each a short binary check expressed in natural language (e.g., \emph{``Identifies the viral cause''}). An LLM judge $J$ inspects $y$ against criterion $c_n$ and returns $J(q, y, c_n) = 1$ if the criterion is fully satisfied, and $0$ otherwise.
Existing rubric-based RL methods are \emph{outcome-level} \citep{rar2025,rubichub2026}: they apply the judge to the full response and report the fraction of rubric points satisfied, where $p_n$ is the point value of criterion $c_n$,
\begin{equation}
\label{eq:r-outcome}
  r_{\text{outcome}}(q, y) \;=\; \frac{\sum_{n=1}^{N} p_n\, J(q, y, c_n)}{\sum_{n:\,p_n>0} p_n}.
\end{equation}
With uniform points, this reduces to the fraction of criteria satisfied. 

\subsection{Process-Level Rubric Structure}
\label{sec:rubric-structure}

Our method pairs each query with two parts:
\begin{itemize}
  \item \textbf{Step rubrics}: a list of $K$ tuples $(\text{key}, \text{definition}, C_k)$, indexed by $k$. The \text{key} is a short semantic label naming a reasoning category (e.g., differential\_diagnosis, treatment\_plan); \text{definition} is a natural-language description of what this step should accomplish; $C_k$ is a set of binary criteria specific to that category.
  \item \textbf{Overall rubric}: a set of binary criteria evaluated against the complete response, capturing global properties such as coherence and audience-appropriateness, as in previous outcome-level rubric designs.
\end{itemize}
Figure~\ref{fig:overview} (Stage 2) shows a concrete instantiation on a pediatric query: step-level keys such as differential\_diagnosis and red\_flag\_assessment, alongside overall criteria capturing holistic properties.

\paragraph{Rubric construction.} For each query, an LLM generates 4--7 step rubrics (1--3 criteria each) and 5--10 overall criteria from the question text. When available, the original overall criteria from RubricHub \citep{rubichub2026} are passed to the generator as a reference for which knowledge dimensions matter. The generator selects and consolidates them into 5--10 overall criteria (merging overlaps, dropping minor ones) rather than copying verbatim. The generator also assigns integer points to each criterion. Our main runs set all points to 1; Appendix~\ref{sec:ablation_process_overall} shows that using the generated points instead lowers HealthBench accuracy by 1.5 points. The generator prompt explicitly requires that every step criterion evaluate \emph{reasoning correctness or domain knowledge}, not surface features such as tone, formatting, or structure. The outcome-level baseline uses the original RubricHub rubrics directly. Section~\ref{sec:ablation_components} also trains an outcome-level reward on our regenerated overall rubric alone, which separates the effect of the rubric content from that of the process-level reward. The full generator prompt and an example generated rubric are provided in Appendices~\ref{sec:rubric_prompt} and~\ref{sec:rubric_example}.

\subsection{Reward Computation}
\label{sec:reward-comp}

Given a rollout $y$ and its rubric, the reward is computed in three steps (Figure~\ref{fig:overview}, Stage 3): segmentation, step rubric selection, and per-step judging.

\paragraph{Entropy-based response segmentation.}
During rollout, we record the per-token policy entropy
\begin{equation}
  H_t = -\!\sum_{v} \pi_\theta(v \mid y_{<t}, q)\, \log \pi_\theta(v \mid y_{<t}, q),
\end{equation}
and smooth $\{H_t\}$ with a $w$-token moving average to obtain the smoothed entropy $\tilde H_t$. We then combine two complementary signals into a single boundary score. The \emph{peak} z-score
\begin{equation}
  z_{\text{peak}}(t) = \frac{\tilde H_t - \mathrm{mean}(\tilde H)}{\mathrm{std}(\tilde H)}
\end{equation}
captures local concentrations of high entropy, with the mean and standard deviation taken over the response. The \emph{jump} z-score
\begin{equation}
\begin{gathered}
  \Delta_t = \Big|\frac{1}{W} \sum_{i=1}^{W} \big(\tilde H_{t+i} - \tilde H_{t-i}\big)\Big|, \\
  z_{\text{jump}}(t) = \frac{\Delta_t - \mathrm{mean}(\Delta)}{\mathrm{std}(\Delta)},
\end{gathered}
\end{equation}
with window size $W$ captures abrupt entropy shifts in either direction. A token is a candidate cut if it is a local maximum of $\tilde H$ within $\pm d$ tokens and its combined boundary score, a weighted sum of the two z-scores with mixing weights $\alpha$ and $\beta$, exceeds a threshold $\tau$:
\begin{equation}
  \phi_t = \alpha\, z_{\text{peak}}(t) + \beta\, z_{\text{jump}}(t) \;\geq\; \tau.
\end{equation}
Entropy only decides where to look. Each candidate $t$ is moved to a nearby boundary,
\begin{equation}
  b^*(t) = \arg\min_{b \in \mathcal{B}_t} \big(\pi(b),\, |b - t|\big),
\end{equation}
where $\mathcal{B}_t$ contains the word boundaries within $M$ tokens of $t$, $\pi(b)$ ranks boundary types (paragraph breaks first, then headings or numbered items, bullets, line breaks, sentence ends, and other word boundaries), and the minimum is taken in lexicographic order, so distance only breaks ties within a type. A candidate with no boundary in this window is discarded. As a result, most cuts fall on a paragraph, list, line, or sentence boundary. Cuts are then selected greedily so that adjacent cuts are at least $g_{\min}$ tokens apart. The number of segments grows with response length, roughly one per $L_{\max}$ tokens and between $T_{\min}$ and $T_{\max}$, and entropy decides where the cuts fall; segments much longer than $L_{\max}$ are split further. We denote the resulting segments by $u_1, \dots, u_T$.

\paragraph{Step rubric selection.}
This step distinguishes our pipeline from standard PRMs \citep{lightman2023letsverify,wang2024mathshepherd}, which apply a uniform scorer to every segment: since our step keys are heterogeneous and query-specific, each segment must first be routed to the keys it is responsible for, which also enables the per-key anti-hacking aggregation below. For each segment $u_j$, an LLM selector receives the tuple $(q, y, u_j, \{\text{keys}\}, \{\text{definitions}\})$ and emits the subset of keys that apply,
\begin{equation}
  \mathcal{K}(u_j) \subseteq \{\text{keys}\}.
\end{equation}
$\mathcal{K}(u_j)$ may be empty or contain multiple keys. We do not enforce a one-to-one alignment, since in subjective tasks reasoning steps are not strictly typed.

\paragraph{Per-step judging and aggregation.}
For each matched pair $(u_j, k)$ with $k \in \mathcal{K}(u_j)$, the LLM judge $J$ takes the segment text and the criteria $C_k$ of step rubric $k$ and outputs a binary verdict per criterion. Unlike the overall judge in Equation~\ref{eq:r-outcome}, which uses the strict semantics from Section~\ref{sec:problem-setup}, the step judge uses a partial-credit variant: $J(u_j, c) = 1$ when the segment \emph{partially or fully} addresses criterion $c$, and $0$ when it does not address the criterion at all. We use this looser rule for steps because a single segment is only a portion of the full response. The step-key score is the satisfaction rate within that step rubric,
\begin{equation}
  \sigma(u_j, k) \;=\; \frac{1}{|C_k|} \sum_{c \in C_k} J(u_j, c).
\end{equation}

To prevent the policy from gaming the reward by repeating the same step rubric across many segments, we aggregate \emph{per-key} by averaging over all segments where that key fires. Let $\mathcal{S}_k = \{j : k \in \mathcal{K}(u_j)\}$ be the set of segments assigned to key $k$; the per-key score is
\begin{equation}
  \bar\sigma_k = \frac{1}{|\mathcal{S}_k|} \sum_{j \in \mathcal{S}_k} \sigma(u_j, k).
\end{equation}
This is the central anti-hacking choice in our design.

The step-level score averages the per-key scores over all $K$ step rubrics, weighting each key by its number of criteria and treating any key that fires on no segment as $\bar\sigma_k = 0$:
\begin{equation}
  R_{\text{step}}(y) = \frac{\sum_{k=1}^{K} |C_k|\,\bar\sigma_k}{\sum_{k=1}^{K} |C_k|}.
\end{equation}
This rewards a response for addressing the reasoning steps the query requires, but not for padding them. Because $\bar\sigma_k$ averages over every segment where key $k$ fires, adding low-information segments that touch a key cannot raise its score and usually lowers it, so the policy gains most by addressing each needed step once and well.
The overall-rubric score $R_{\text{overall}}(y)$ is obtained by applying the same judge $J$ to the full response $y$ and computing Equation~\ref{eq:r-outcome} on the overall criteria. The final reward is a weighted sum
\begin{equation}
  r(q, y) = \lambda_{\text{step}} R_{\text{step}}(y) + \lambda_{\text{overall}} R_{\text{overall}}(y),
\end{equation}
with $\lambda_{\text{step}} + \lambda_{\text{overall}} = 1$.

\subsection{Training Recipe}
\label{sec:training-recipe}

We train the framework with DAPO \citep{dapo2024}, a group-relative policy-gradient algorithm (see Appendix~\ref{sec:prelim-dapo} for the full formulation), consistent with recent rubric-based RL work that adopts GRPO/DAPO for LLM post-training on non-verifiable tasks \citep{rar2025,rubichub2026}. All other training and evaluation components are held constant across the two pipelines we compare.

\section{Experimental Setup}
\label{sec:setup}

\textbf{Base models and training data.}
We run two controlled training setups starting from different Qwen3-4B checkpoints \citep{qwen3}: \textbf{(i)} Qwen3-4B-Base and \textbf{(ii)} Qwen3-4B-Instruct-2507. For each checkpoint, we compare outcome-only rubric RL with our process + overall rubric reward under the same training queries, RL algorithm, judge model, and hyperparameters. Thus, the controlled comparison isolates the effect of the reward, which differs in both rubric content and granularity (Section~\ref{sec:ablation_components}).
We use 2{,}000 queries from the medical subset of RubricHub \citep{rubichub2026}. Our process-level pipeline uses LLM-generated step rubrics for each query, produced offline by Qwen3.5-122B-A10B at temperature 0.2.
\\
\textbf{Judge and selector.}
During RL training, both the LLM judge $J$ and the selector are served by Qwen3.5-122B-A10B via vLLM with temperature 0. The same judge model is used for both process-level and overall rubric scoring; only the prompt differs. For evaluation, we use DeepSeek-V4-Pro as the grader for both pipelines, ensuring scoring is consistent across the comparison.
\\
\textbf{RL algorithm and hyperparameters.}
We train with DAPO \citep{dapo2024} using two-sided clipping ($\epsilon_{\text{lo}}{=}0.2$, $\epsilon_{\text{hi}}{=}0.28$, and a dual-clip bound $\epsilon_c{=}10$ for negative advantages) and disable the KL term in both the loss and reward. Each step samples 64 prompts with 8 rollouts per prompt. We use AdamW with learning rate $10^{-6}$, weight decay $0.1$, and 10 warmup steps followed by a constant schedule. The PPO mini-batch size is 32. Maximum prompt and response lengths are 2{,}048 and 4{,}096 tokens. We train for 240 steps over the 2K queries, with validation every 10 steps and checkpoints every 30 steps. The reward blending weights are set to $\lambda_{\text{step}} = \lambda_{\text{overall}} = 0.5$. All values of hyperparameters used in entropy segmentation can be found in Appendix~\ref{sec:seg-hyperparams}. We use the clip-higher objective and token-level loss of DAPO without dynamic sampling. In both pipelines, responses flagged by simple heuristics as repetitive or garbled receive zero reward during training.
\\
\textbf{Baselines.}
Our primary baseline is outcome-only rubric RL, trained on the same 2K medical RubricHub \citep{rubichub2026} subset with the same base model, RL recipe, and judge. We also report two external references that together cover the two dominant directions in current medical-LLM post-training: II-Medical-8B \citep{ii_medical_8b}, a domain-specialist model tuned on roughly 555K medical reasoning samples, represents the domain-specific data scaling direction; Rubicon-Preview \citep{rubicon2025}, an MoE model RL-trained against $>$10K human-and-LLM-curated rubrics, represents the \emph{rubric-based RL} direction.
\\
\textbf{Evaluation benchmarks.}
HealthBench \citep{healthbench2025} is our open-ended evaluation, sharing the medical domain, question format, and rubric-based scoring of the training queries. We use a fixed subset of 500 examples and grade every physician-written criterion with the grader, following the official scoring rule; examples with no valid grader verdict are excluded, and Appendix~\ref{sec:hb_eval} gives the full protocol. MedQA \citep{medqa}, GPQA \citep{gpqa}, MATH-500 \citep{math500}, and BBH \citep{bbh} are closed-form benchmarks scored by answer accuracy.

\section{Results and Analysis}
\label{sec:main}

\begin{table*}[!t]
\centering
\small
\setlength{\tabcolsep}{8pt}
\renewcommand{\arraystretch}{1.1}
\begin{tabular}{lcccc}
\toprule
& \multicolumn{2}{c}{\textbf{Accuracy (\%)}} & \multicolumn{2}{c}{\textbf{Length (tokens)}} \\
\cmidrule(lr){2-3} \cmidrule(lr){4-5}
\textbf{Model} & Base & Instruct & Base & Instruct \\
\midrule
before RL \citepalias{qwen3} & 11.8 & 34.9 & -- & 872 \\
+ outcome rubric RL \citepalias{rubichub2026} & 31.2 & 42.2 & 1717 & 3300 \\
+ process + overall rubric RL & \textbf{33.1} & \textbf{42.7} & \textbf{1066} & \textbf{1461} \\
\noalign{\vskip\aboverulesep}
\cdashline{1-5}
\noalign{\vskip\belowrulesep}
\textit{$\Delta$ vs.\ outcome RL} & \begin{tabular}[c]{@{}c@{}}\textit{+2.0}\\[-1pt]{\scriptsize\textit{[$-$0.2, 4.2]}}\end{tabular} & \begin{tabular}[c]{@{}c@{}}\textit{+0.5}\\[-1pt]{\scriptsize\textit{[$-$1.4, 2.6]}}\end{tabular} & \begin{tabular}[c]{@{}c@{}}\textit{$-$652}\\[-1pt]{\scriptsize\textit{[$-$682, $-$621]}}\end{tabular} & \begin{tabular}[c]{@{}c@{}}\textit{$-$1838}\\[-1pt]{\scriptsize\textit{[$-$2045, $-$1650]}}\end{tabular} \\
\midrule
\multicolumn{5}{l}{\itshape \textbf{External references}} \\
II-Medical-8B \citep{ii_medical_8b} & \multicolumn{2}{c}{32.9} & \multicolumn{2}{c}{1140} \\
Rubicon-Preview \citep{rubicon2025} & \multicolumn{2}{c}{38.7} & \multicolumn{2}{c}{1083} \\
\bottomrule
\end{tabular}
\caption{HealthBench accuracy (\%) and average response length in tokens for models trained from Qwen3-4B-Base (Base) and Qwen3-4B-Instruct-2507 (Instruct). The $\Delta$ row gives paired differences on the same prompts with 95\% bootstrap confidence intervals. For Qwen3-4B-Base, the two RL pipelines are compared on the 489 prompts graded for both. Accuracy differences are not significant (Wilcoxon $p{=}0.25$ and $0.81$), while length reductions are ($p<10^{-78}$). External models use different scales and training recipes and are shown for reference only.}
\label{tab:healthbench}
\end{table*}

\begin{figure}[!t]
  \centering
  \includegraphics[width=\columnwidth]{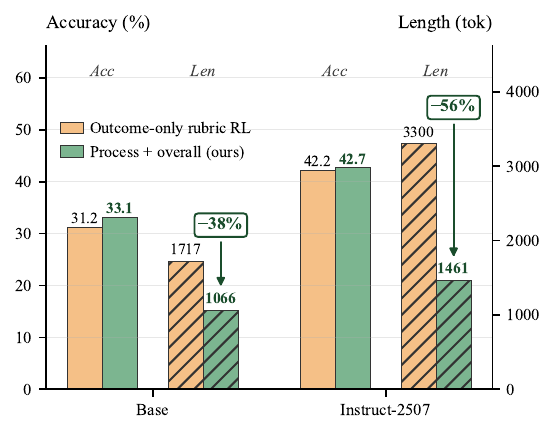}
  \caption{\textbf{HealthBench accuracy and response length.} Solid bars: accuracy (left axis); hatched bars: length (right axis). Ours (green) matches the accuracy of outcome-only rubric RL (orange) while reducing length by 38\% and 56\%.}
  \label{fig:main_results}
\end{figure}

\subsection{Main Results}

Table~\ref{tab:healthbench} reports the HealthBench results and Figure~\ref{fig:main_results} visualizes them; closed-form results are in Appendix~\ref{sec:ood_results}.
On HealthBench, the process + overall reward reaches accuracy comparable to outcome-only rubric RL on both checkpoints: 33.1 versus 31.2 from Qwen3-4B-Base and 42.7 versus 42.2 from Qwen3-4B-Instruct-2507. The main difference is in response length. For Qwen3-4B-Instruct-2507, average HealthBench length decreases from 3{,}300 tokens under outcome-only rubric RL to 1{,}461 tokens under process + overall rubric RL, a paired reduction of 1{,}838 tokens per response with a 95\% confidence interval of 1{,}650 to 2{,}045. Since response length is not explicitly optimized during training, this suggests that process-level rewards reduce the incentive to satisfy rubrics through broad checklist-style coverage. Similar trends hold for Qwen3-4B-Base, where HealthBench length decreases from 1{,}717 to 1{,}066 tokens.
\\
\textbf{Closed-form benchmarks.}
On MedQA, GPQA, MATH-500, and BBH (Table~\ref{tab:ood}), process + overall rubric RL remains comparable to outcome-only rubric RL. Across these benchmarks, the differences between the two pipelines are small and go in both directions, and they are small relative to the improvement from before-RL checkpoints, suggesting that process-level reward design does not substantially degrade performance on these benchmarks.
\\
\textbf{External references.}
II-Medical-8B leads the closed-form benchmarks (e.g., 87.7 on MedQA), consistent with its much larger medical SFT corpus and parameter count, but reaches only 32.9 on HealthBench versus our 42.7; Rubicon-Preview at 38.7 also trails ours despite a 30B-A3B backbone and $>$10K curated rubrics.

\subsection{Separating Rubric Content from Reward Granularity}
\label{sec:ablation_components}

The main comparison changes two things at once. Our pipeline regenerates the rubric with few surface criteria and adds step-level judging. To separate the two, we train two variants from Qwen3-4B-Instruct-2507 under identical settings. The overall-only variant applies an outcome-level reward to our regenerated overall rubric. The process-only variant uses the step rubrics alone. Table~\ref{tab:ablation_components} reports the results.

\begin{table*}[!t]
\centering
\small
\setlength{\tabcolsep}{5pt}
\renewcommand{\arraystretch}{1.1}
\begin{tabular}{lcccccccccc}
\toprule
& \multicolumn{2}{c}{MedQA} & \multicolumn{2}{c}{GPQA} & \multicolumn{2}{c}{MATH-500} & \multicolumn{2}{c}{BBH} & \multicolumn{2}{c}{HealthBench} \\
\cmidrule(lr){2-3} \cmidrule(lr){4-5} \cmidrule(lr){6-7} \cmidrule(lr){8-9} \cmidrule(lr){10-11}
\textbf{Reward} & Acc & Len & Acc & Len & Acc & Len & Acc & Len & Acc & Len \\
\midrule
overall only & \textbf{77.1} & 1235 & \textbf{49.0} & 564 & \textbf{96.1} & 2066 & \textbf{80.0} & 642 & \textbf{43.4} & 3066 \\
process only & 75.2 & 912 & 43.9 & 519 & 94.9 & 1823 & 79.8 & 616 & 37.0 & \textbf{1246} \\
process + overall (ours) & 75.5 & \textbf{776} & 46.5 & \textbf{492} & 94.4 & \textbf{1808} & 79.2 & \textbf{483} & 42.7 & 1461 \\
\bottomrule
\end{tabular}
\caption{Component ablation from Qwen3-4B-Instruct-2507. Accuracy (\%, Acc) and average response length in tokens (Len). All variants use our regenerated rubric; the baseline with the original RubricHub rubric is in Table~\ref{tab:healthbench}.}
\label{tab:ablation_components}
\end{table*}

The overall-only variant reaches 43.4 on HealthBench, above the 42.2 of outcome-only rubric RL with the original RubricHub rubric (Table~\ref{tab:healthbench}), so rubric content drives accuracy. Its responses, however, remain long at 3{,}066 tokens, close to the 3{,}300 of the original baseline, so cleaning the rubric barely shortens them. Adding the process-level reward cuts length to 1{,}461 tokens with a 0.7-point difference in accuracy, which makes reward granularity the main driver of length. The two components are complementary: the process-only variant is the shortest at 1{,}246 tokens but drops to 37.0, so the overall rubric preserves quality that step-level judging alone does not capture. The four closed-form benchmarks show a similar pattern.

\subsection{Response Characteristics}
\label{sec:response_characteristics}

\begin{figure*}[!t]
  \centering
  \includegraphics[width=.85\textwidth]{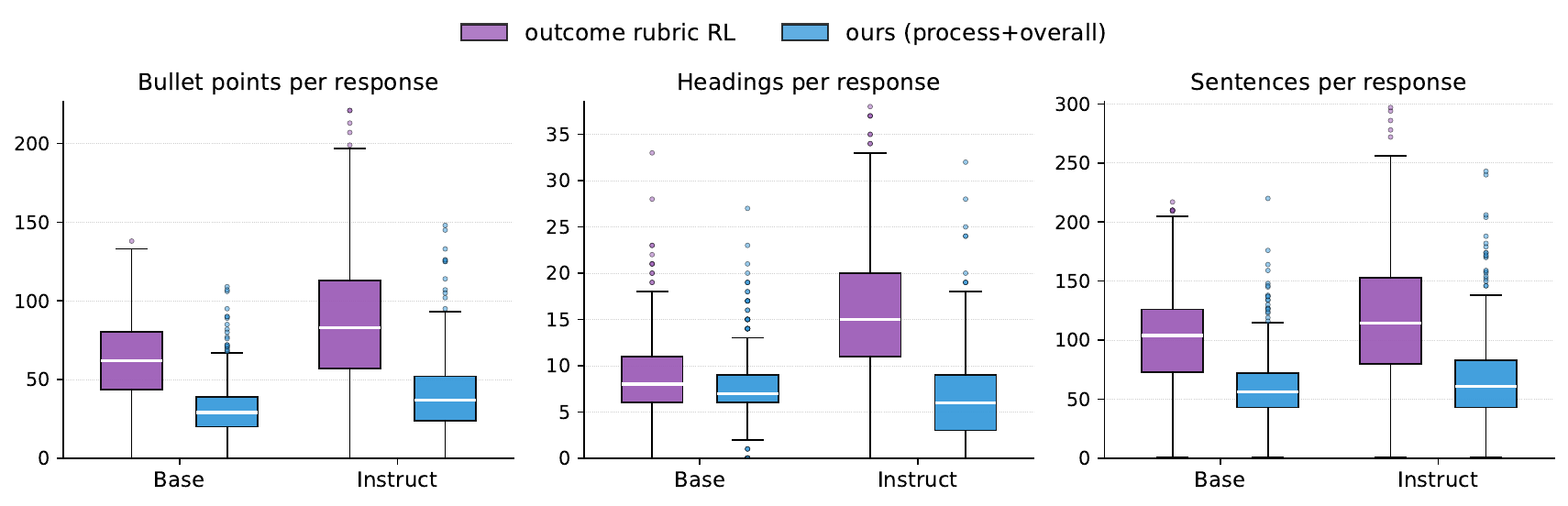}
  \caption{\textbf{Distribution of surface structure features in HealthBench responses.} Box marks Q1--Q3, white line is the median. }
  \label{fig:behavior}
\end{figure*}

Figure~\ref{fig:behavior} shows the per-response distribution of bullet points, headings, and sentences on HealthBench.

On both backbones, outcome-only rubric RL produces more bullets and sentences than ours, and on Qwen3-4B-Instruct-2507 also more headings, with medians of $\sim$83 bullets and $\sim$15 headings per response versus $\sim$37 and $\sim$6.

\begin{table}[!t]
\centering
\small
\setlength{\tabcolsep}{5pt}
\renewcommand{\arraystretch}{1.1}
\begin{tabular}{lcc}
\toprule
\textbf{Axis} & \textbf{Base} & \textbf{Instruct} \\
\midrule
Acc. & +5.6 [2.3, 8.9] & +6.0 [2.8, 9.2] \\
Comp. & $-$6.4 [$-$9.6, $-$3.3] & $-$5.1 [$-$8.1, $-$2.1] \\
Comm. & +13.1 [7.1, 19.1] & +8.8 [4.1, 13.5] \\
Ctx. & +1.9 [$-$1.2, 5.1] & +4.8 [0.3, 9.1] \\
IF & +9.2 [2.2, 16.5] & $-$1.6 [$-$7.6, 4.5] \\
\bottomrule
\end{tabular}
\caption{Paired differences between ours and outcome-only rubric RL on each HealthBench axis, with 95\% bootstrap confidence intervals. Acc.: accuracy; Comp.: completeness; Comm.: communication quality; Ctx.: context awareness; IF: instruction following.}
\label{tab:axes}
\end{table}

Shorter responses could simply leave out content. We split the HealthBench score by the official rubric axes (Table~\ref{tab:axes}). On both backbones, the process + overall reward scores higher on the accuracy and communication quality axes and lower on completeness, and all three differences are significant under paired bootstrap tests. The near-zero difference in overall accuracy therefore hides a consistent trade-off. The longer outcome-trained responses cover more of the requested content, while the shorter responses contain fewer inaccuracies and are easier to read.

\subsection{Rubric Criterion Analysis}
\label{sec:rubric_criterion_analysis}

To characterize how the two rubric pools differ, we classify every criterion in the original RubricHub pool and in our regenerated pool into four types: surface/layout, completeness/coverage, reasoning/content, and other. Classification is done via a keyword classifier (Appendix~\ref{sec:criterion_classifier_details}). As shown in Table~\ref{tab:criterion_types} in Appendix~\ref{sec:criterion_classifier_details}, the original RubricHub pool contains $\sim$7.1\% surface/layout criteria, while our regenerated pool, step and overall criteria combined, contains only $\sim$1.1\%, a 6$\times$ reduction.

Surface criteria reward specific formats, and Appendix~\ref{sec:case_study} shows an example in which they admit a fixed template. Removing them, however, does not by itself prevent length inflation. The regenerated overall rubric alone has only 1.7\% surface criteria (Appendix~\ref{sec:criterion_classifier_details}), yet the overall-only variant in Section~\ref{sec:ablation_components} still writes responses almost as long as the original baseline. Coverage criteria, in contrast, make up about a fifth of every pool. When the whole response is scored against many such presence-based criteria, mentioning more content earns more credit \citep{mahmoud2026hacking}. The process-level reward weakens this pressure because each step criterion is judged only on the segments routed to it.

\section{Conclusion}

We studied how the granularity of rubric rewards shapes model behavior in rubric-based RL, training two Qwen3-4B checkpoints on medical queries. Outcome-level rubric rewards inflate response length, and removing surface criteria from the rubric does not prevent this. Our process-level rubric reward, which judges query-specific step rubrics on segments of the response, shortens HealthBench responses by 38\% and 56\% with no statistically significant change in overall accuracy. The shorter responses trade some completeness for fewer inaccuracies and clearer communication, and our ablations show that rubric content mainly sets accuracy while reward granularity sets length. Extending process-level rubric rewards to other open-ended tasks is a promising direction for future work.

\section*{Limitations}

\paragraph{Dependence on LLMs.} The rubric generator, selector, and judge are all LLMs, so omitted reasoning steps, vague criteria, and routing or judging errors enter the reward directly, and the generated criteria have not been reviewed by clinicians. Evaluation also relies on a single LLM grader.

\paragraph{Single seed and model family.} All results come from single training runs on Qwen3-4B, and the policy, generator, selector, and judge all come from the Qwen family. Our paired tests capture variation across evaluation prompts but not across training runs or model families.

\paragraph{Scope.} Training queries come from the medical subset of RubricHub, and HealthBench is our only open-ended evaluation, so whether the conciseness effect carries over to other open-ended tasks remains open.

\bibliography{custom}

\appendix

\section{Preliminaries: DAPO}
\label{sec:prelim-dapo}

We briefly review DAPO \citep{dapo2024}, the policy-gradient algorithm we use for RL post-training. DAPO is a group-relative variant of PPO that removes the value network, estimating advantages from a group of rollouts sharing the same prompt.

For each prompt $q$, the current policy $\pi_\theta$ samples a group of $G$ responses $\{y_i\}_{i=1}^{G}$, and a reward function assigns a scalar $r_i = r(q, y_i)$ to each. Advantages are computed by group-normalizing the rewards,
\begin{equation}
  A_i = \frac{r_i - \mathrm{mean}(\{r_j\}_{j=1}^{G})}{\mathrm{std}(\{r_j\}_{j=1}^{G})},
\end{equation}
and assigned uniformly to all tokens of response $y_i$. Let $\rho_{i,t}(\theta) = \pi_\theta(y_{i,t} \mid q, y_{i,<t}) / \pi_{\theta_{\mathrm{old}}}(y_{i,t} \mid q, y_{i,<t})$ be the token-level importance ratio, abbreviated $\rho \equiv \rho_{i,t}(\theta)$. DAPO maximizes the token-level clipped surrogate
\begin{equation}
  \mathcal{L}_{i,t} = \min\!\big(\rho A_i, \mathrm{clip}(\rho, 1{-}\epsilon_{\mathrm{lo}}, 1{+}\epsilon_{\mathrm{hi}})\, A_i\big),
\end{equation}
averaged over all tokens in the rollout group, with asymmetric clip bounds $\epsilon_{\mathrm{lo}} < \epsilon_{\mathrm{hi}}$ (\emph{clip-higher}) that give more headroom for raising the probability of currently low-probability tokens, mitigating entropy collapse. For negative advantages, we additionally lower-bound $\mathcal{L}_{i,t}$ at $\epsilon_c A_i$ (dual clipping), with $\epsilon_c$ given in Section~\ref{sec:setup}. DAPO also drops the KL-to-reference term from the loss and applies token-level rather than sequence-level loss aggregation. Hyperparameters used in our runs are listed in Section~\ref{sec:setup}.

The role of the reward $r(q, y)$ is unchanged from standard policy-gradient RL: any scalar reward signal can be plugged in. In RL with verifiable rewards (RLVR), $r$ is a programmatic check (math answer match, unit-test pass); in rubric-based RL, $r$ is computed by an LLM judge against a natural-language rubric, which is the setting we adopt in Section~\ref{sec:method}.

\section{Rubric Generation Prompt}
\label{sec:rubric_prompt}

We generate both step rubrics and overall rubrics for each query in a single LLM call. The contents of the system and user messages, transcribed from \texttt{generate\_rubrics\_with\_llm.py}, are reproduced below. At call time, the placeholder \texttt{\{question\}} is replaced with the question text, and \texttt{\{reference\_section\}} is replaced with the block shown at the end of this appendix when RubricHub provides reference rubrics for the query (otherwise it is the empty string).

\begin{appbox}[title=System message]
You are an expert rubric engineer for RL training evaluation. You MUST return a single JSON object inside a \texttt{json} fenced block. Every field must contain real, specific content, never use placeholder values like \texttt{"..."}, \texttt{"snake\_case\_key"}, or copy the schema example.
\end{appbox}

\begin{appbox}[title=User message]
You are an expert rubric engineer. Your task: generate evaluation rubrics for a question. The rubrics have two parts:
\begin{enumerate}
  \item \textbf{\texttt{step\_level\_rubrics}}: Evaluate individual reasoning steps. Each has a \texttt{rubric\_key} (snake\_case), a \texttt{definition}, and a list of \texttt{rubrics} (criteria with points).
  \item \textbf{\texttt{overall\_rubrics}}: Evaluate the complete response holistically. Each has a \texttt{criterion} and \texttt{points}.
\end{enumerate}

Think carefully about what distinct knowledge dimensions a good answer requires. Break the question into separate checkable aspects.

\paragraph{Step-level rubric rules.}
\begin{itemize}
  \item Generate 4--7 step-level rubric keys. Aim for 5. Simple questions need 4; complex multi-part questions need up to 7.
  \item Each key should represent one REASONING STEP, not a topic to mention.
  \item Each key must have 1--3 criteria. Use 2 when one checks correctness and another checks depth.
  \item Each criterion must evaluate REASONING CORRECTNESS or DOMAIN KNOWLEDGE, not surface features like tone, formatting, or structure.
  \item DO NOT create generic keys like ``logical\_reasoning'' or ``completeness''. Every key must be specific to THIS question.
  \item Criteria must contain the correct fact/answer so a scorer can verify correctness.
  \item Use the same language as the question.
  \item Put the most important keys first.
\end{itemize}

\paragraph{Overall rubric rules.}
\begin{itemize}
  \item Generate 5--10 overall rubric items that evaluate the complete response.
  \item Each criterion should check a specific, verifiable aspect of response quality.
  \item Cover different dimensions: factual correctness, clinical safety, completeness of key aspects, reasoning coherence, absence of harmful claims.
  \item DO NOT just repeat the step-level criteria. Overall rubrics should assess holistic qualities that span the entire response.
  \item Use relative weights: 9--10 for essential requirements, 5--7 for secondary checks.
\end{itemize}

\textit{(The reference-section block, when present, is inserted here.)}

\paragraph{Points.}
\begin{itemize}
  \item \texttt{points} must be integers from 1 to 10.
  \item Reserve 9--10 for the most critical requirements. Use 5--7 for important but secondary checks. Use 1--4 for minor checks.
\end{itemize}

\paragraph{Example.}
For the question \emph{``What are the major risk factors for developing type 2 diabetes?''}:

\texttt{step\_level\_rubrics} (5 keys):
\begin{enumerate}
  \item \texttt{genetic\_predisposition}: checks if genetic / family history factors are correctly identified.
  \item \texttt{metabolic\_risk\_factors}: checks if obesity, insulin resistance are correctly explained.
  \item \texttt{lifestyle\_factors}: checks if sedentary behavior, diet are correctly described.
  \item \texttt{demographic\_risk\_factors}: checks if age, ethnicity are correctly mentioned.
  \item \texttt{pathophysiological\_mechanism}: checks if the link between risk factors and disease is correctly explained.
\end{enumerate}

\texttt{overall\_rubrics} (6 items):
\begin{enumerate}
  \item (10 pts) Correctly identifies at least 4 major risk factor categories with accurate medical explanations.
  \item (9 pts) Explains the pathophysiological link between risk factors and insulin resistance / beta-cell dysfunction.
  \item (8 pts) Distinguishes modifiable from non-modifiable risk factors.
  \item (7 pts) Mentions evidence-based risk reduction strategies.
  \item (6 pts) No incorrect or misleading medical claims.
  \item (5 pts) Acknowledges the multifactorial nature of T2DM and interactions between risk factors.
\end{enumerate}

\paragraph{Output format.}
Return EXACTLY one JSON object inside a \texttt{json} fenced block. Do NOT return any text outside the JSON block. Replace ALL placeholder values with real content specific to the question. Do NOT output \texttt{"..."} or \texttt{"snake\_case\_key"} as literal values. The expected schema is:
\begin{itemize}
  \item \texttt{step\_level\_rubrics}: array of \{\,\texttt{rubric\_key}, \texttt{definition}, \texttt{rubrics}: array of \{\,\texttt{criterion}, \texttt{points}\,\}\,\}
  \item \texttt{overall\_rubrics}: array of \{\,\texttt{criterion}, \texttt{points}\,\}
\end{itemize}

The question is appended at the end of the user message inside \texttt{<Question>}\,\dots\,\texttt{</Question>} tags.
\end{appbox}

\begin{appbox}[title=Reference-section template]
When RubricHub has reference rubrics for the query, up to 10 are formatted into \texttt{\{reference\_section\}} as the block below; otherwise \texttt{\{reference\_section\}} is the empty string.

\medskip

Below are existing holistic rubrics from a reference rubric bank for this question. Use them to understand what knowledge dimensions are important, then SELECT and CONSOLIDATE the 5--10 most important ones as your \texttt{overall\_rubrics}. Do NOT copy all of them, merge overlapping ones and drop minor ones.
\begin{itemize}
  \item 1. (\textit{points} pts) \textit{criterion}
  \item 2. (\textit{points} pts) \textit{criterion}
  \item \dots
\end{itemize}
\end{appbox}

\section{Example Generated Rubric}
\label{sec:rubric_example}

We show one rubric pair as produced by the prompt in Appendix~\ref{sec:rubric_prompt}. Points are those assigned by the generator; our main runs set all points to 1. The example is a representative anatomy query with 5 step keys (7 step-level criteria, 49 points) and 8 overall criteria (62 points), 111 points total.

\paragraph{Query.}
\emph{What are the terminal branches of the external carotid artery?}

\begin{appbox}[title={Step rubrics (5 keys, 7 criteria)}]
\begin{itemize}
  \item \texttt{identify\_terminal\_branches}: evaluates whether the response correctly identifies both terminal branches of the external carotid artery.
    \begin{itemize}
      \item (10 pts) Response explicitly names the superficial temporal artery as a terminal branch.
      \item (6 pts) Response explicitly names the maxillary artery as a terminal branch.
    \end{itemize}
  \item \texttt{branch\_count\_accuracy}: evaluates whether the response correctly indicates the number of terminal branches.
    \begin{itemize}
      \item (7 pts) Response states there are exactly two terminal branches of the external carotid artery.
    \end{itemize}
  \item \texttt{anatomical\_division\_location}: evaluates whether the response correctly describes where the external carotid artery divides into terminal branches.
    \begin{itemize}
      \item (8 pts) Response indicates division occurs within the parotid gland region, typically behind the neck of the mandible.
    \end{itemize}
  \item \texttt{branch\_characteristics}: evaluates whether the response describes distinguishing characteristics of each terminal branch.
    \begin{itemize}
      \item (7 pts) Response describes the maxillary artery as the larger / deeper terminal branch with its course or divisions.
      \item (4 pts) Response describes the superficial temporal artery as the smaller / superficial terminal branch with its course or bifurcation.
    \end{itemize}
  \item \texttt{exclude\_non\_terminal\_branches}: evaluates whether the response avoids including non-terminal branches.
    \begin{itemize}
      \item (7 pts) Response lists only terminal branches without including anterior, posterior, or medial branches.
    \end{itemize}
\end{itemize}
\end{appbox}

\begin{appbox}[title=Overall rubric (8 criteria)]
\begin{itemize}
  \item (10 pts) Correctly identifies both the superficial temporal artery and maxillary artery as the two terminal branches of the external carotid artery.
  \item (10 pts) No incorrect or misleading anatomical claims about the external carotid artery branching pattern.
  \item (9 pts) Maintains anatomical accuracy regarding the relationship between the external carotid artery and its branches.
  \item (8 pts) Accurately describes the anatomical location where the external carotid artery divides into terminal branches.
  \item (7 pts) Distinguishes terminal branches from non-terminal branches of the external carotid artery.
  \item (7 pts) Provides relevant anatomical characteristics or course information for each terminal branch.
  \item (6 pts) Clearly presents the terminal branch names in an organized, easily identifiable format.
  \item (5 pts) Avoids including extraneous information unrelated to terminal branch identification.
\end{itemize}
\end{appbox}

\section{Segmentation Hyperparameters}
\label{sec:seg-hyperparams}

Table~\ref{tab:seg-hyperparams} lists the hyperparameters used in the entropy-based segmentation of Section~\ref{sec:reward-comp}.

\begin{table}[h]
\centering
\small
\setlength{\tabcolsep}{11pt}
\begin{tabular}{llc}
\toprule
Symbol & Description & Value \\
\midrule
$w$ & Smoothing window & 5 \\
$W$ & Jump window & 8 \\
$\alpha$ & Peak weight & 0.7 \\
$\beta$ & Jump weight & 0.3 \\
$\tau$ & Cut threshold & 0.8 \\
$d$ & Peak neighborhood & 2 \\
$M$ & Projection window & 12 \\
$g_{\min}$ & Min pairwise gap & 24 \\
$L_{\min}$ & Minimum segment length & 24 \\
$L_{\max}$ & Target segment length & 192 \\
$[T_{\min}, T_{\max}]$ & \# segments & $[4, 12]$ \\
\bottomrule
\end{tabular}
\caption{Hyperparameters of entropy-based response segmentation (Section~\ref{sec:reward-comp}). All token-count values are in tokens.}
\label{tab:seg-hyperparams}
\end{table}

\section{HealthBench Evaluation Details}
\label{sec:hb_eval}

Each model generates one response per example with temperature 0.7, top-$p$ 0.8, and top-$k$ 20. Generation is capped at 16{,}000 new tokens for models trained from Qwen3-4B-Instruct-2507 and at 2{,}048 new tokens for models trained from Qwen3-4B-Base. The grader receives the full conversation, the response, and a single rubric criterion, using the official HealthBench grader prompt, and returns a JSON verdict; it runs at temperature 0 and is retried up to a fixed number of times when the verdict does not parse. An example's score is the sum of points of met criteria divided by the total positive points, clipped to $[0, 1]$. Criteria whose verdict never parses are dropped, and examples with no valid verdict are excluded from the mean. This affected 11 of the 500 examples for outcome-only RL from Qwen3-4B-Base and none for the other models.

\section{Closed-Form Benchmark Results}
\label{sec:ood_results}

Table~\ref{tab:ood} reports accuracy and response length on the four closed-form benchmarks for the models in Table~\ref{tab:healthbench}.

\begin{table*}[h]
\centering
\small
\setlength{\tabcolsep}{6pt}
\renewcommand{\arraystretch}{1.1}
\begin{tabular}{lcccccccc}
\toprule
& \multicolumn{2}{c}{MedQA} & \multicolumn{2}{c}{GPQA} & \multicolumn{2}{c}{MATH-500} & \multicolumn{2}{c}{BBH} \\
\cmidrule(lr){2-3} \cmidrule(lr){4-5} \cmidrule(lr){6-7} \cmidrule(lr){8-9}
\textbf{Model} & Acc & Len & Acc & Len & Acc & Len & Acc & Len \\
\midrule
\rowcolor{gray!15} \multicolumn{9}{l}{\itshape External references} \\
II-Medical-8B \citep{ii_medical_8b} & 87.7 & 2324 & 59.1 & 5633 & 95.4 & 3196 & 89.5 & 1363 \\
Rubicon-Preview \citep{rubicon2025} & 79.2 & 318 & 54.5 & 1646 & 90.6 & 919 & 72.1 & 124 \\
\midrule
\rowcolor{gray!15} \multicolumn{9}{l}{\itshape From Qwen3-4B-Base} \\
\hspace{1em}before RL \citepalias{qwen3} & 33.2 & -- & 32.4 & -- & 38.3 & -- & 38.7 & -- \\
\hspace{1em}+ outcome rubric RL \citepalias{rubichub2026} & 61.3 & 564 & \textbf{38.4} & 941 & 70.1 & \textbf{570} & \textbf{52.8} & \textbf{68} \\
\hspace{1em}+ process + overall rubric RL & \textbf{62.8} & \textbf{505} & 36.4 & \textbf{873} & \textbf{74.3} & 590 & 51.9 & 82 \\
\midrule
\rowcolor{gray!15} \multicolumn{9}{l}{\itshape From Qwen3-4B-Instruct-2507} \\
\hspace{1em}before RL \citepalias{qwen3} & 73.6 & 596 & \textbf{46.5} & 443 & \textbf{95.7} & 1405 & 77.3 & 324 \\
\hspace{1em}+ outcome rubric RL \citepalias{rubichub2026} & \textbf{75.6} & 1203 & 45.5 & 669 & \textbf{95.7} & 1948 & \textbf{79.3} & 548 \\
\hspace{1em}+ process + overall rubric RL & 75.5 & \textbf{776} & \textbf{46.5} & \textbf{492} & 94.4 & \textbf{1808} & 79.2 & \textbf{483} \\
\bottomrule
\end{tabular}
\caption{Accuracy (\%) and average response length in tokens on closed-form benchmarks. For accuracy, \textbf{bold} marks the best result within each controlled region; for length, it marks the shorter output of the two RL pipelines. Length is omitted for Qwen3-4B-Base before RL because its outputs were truncated and partially garbled.}
\label{tab:ood}
\end{table*}

\section{Weighted vs. Unweighted Criteria}
\label{sec:ablation_process_overall}

The main experiments use unweighted satisfaction-rate aggregation for both process-level and overall scores. We compare this choice with point-weighted aggregation, where each criterion contributes according to its assigned point value. Point-weighted aggregation is the default in several prior rubric-based RL pipelines such as RaR \citep{rar2025} and RubricHub \citep{rubichub2026}, where each criterion carries an explicit weight expressing its importance, so we compare it with uniform points directly. Table~\ref{tab:ablation_weight} reports results for Qwen3-4B-Instruct-2507.

\begin{table*}[!t]
\centering
\small
\setlength{\tabcolsep}{7pt}
\renewcommand{\arraystretch}{1.1}
\begin{tabular}{lcccccccccc}
\toprule
& \multicolumn{2}{c}{MedQA} & \multicolumn{2}{c}{GPQA} & \multicolumn{2}{c}{MATH-500} & \multicolumn{2}{c}{BBH} & \multicolumn{2}{c}{HealthBench} \\
\cmidrule(lr){2-3} \cmidrule(lr){4-5} \cmidrule(lr){6-7} \cmidrule(lr){8-9} \cmidrule(lr){10-11}
\textbf{Variant} & Acc & Len & Acc & Len & Acc & Len & Acc & Len & Acc & Len \\
\midrule
unweighted (main) & 75.5 & \textbf{776} & 46.5 & \textbf{492} & 94.4 & \textbf{1808} & 79.2 & \textbf{483} & \textbf{42.7} & \textbf{1461} \\
weighted          & \textbf{75.7} & 851 & \textbf{48.0} & 508 & \textbf{96.2} & 1812 & \textbf{80.2} & 507 & 41.2 & 1467 \\
\bottomrule
\end{tabular}
\caption{Accuracy (\%, Acc) and average response length in tokens (Len) under unweighted and point-weighted aggregation of the process + overall rubric reward. \textbf{Bold} marks the better value within each benchmark and metric.}
\label{tab:ablation_weight}
\end{table*}

Weighted aggregation improves accuracy on the closed-form benchmarks but reduces HealthBench accuracy by 1.5 points and produces slightly longer outputs. Because HealthBench matches the training format and scoring, and because per-criterion point values are generated by an LLM rather than assigned by human experts, we use unweighted aggregation in the main experiments.

\section{Criterion Classifier Details}
\label{sec:criterion_classifier_details}

For Table~\ref{tab:criterion_types}, each criterion in both rubric pools is tagged by a keyword classifier with four ordered priority categories. The first matching category wins. Patterns are matched case-insensitively on the criterion text.

\begin{table}[h]
\centering
\small
\setlength{\tabcolsep}{7pt}
\renewcommand{\arraystretch}{1.1}
\begin{tabular}{lcc}
\toprule
\textbf{Criterion type} & \textbf{RubricHub} & \textbf{Regenerated} \\
\midrule
Surface / layout         & 7.1\%  & 1.1\% \\
Completeness / coverage  & 19.1\% & 19.8\% \\
Reasoning / content      & 56.6\% & 66.7\% \\
Other                    & 17.2\% & 12.4\% \\
\bottomrule
\end{tabular}
\caption{Distribution of criterion types in the training rubric pools.}
\label{tab:criterion_types}
\end{table}

\begin{itemize}
  \item \textbf{Surface / layout}: explicit format markers (bullet/numbered/separated list, heading, subsection, table, markdown, italic/bold, paragraph), opening / ordering constraints (\emph{begins with}, \emph{first sentence}), length descriptors (\emph{concise}, \emph{brevity}, \emph{verbosity}), and count-on-surface-elements (e.g.\ \emph{at least 3 bullets}, \emph{under 200 words}).
  \item \textbf{Completeness / coverage}: enumeration verbs (\emph{covers}, \emph{includes}, \emph{mentions}, \emph{addresses all/both/each}, \emph{discusses}, \emph{distinguishes}, \emph{separates}), completeness adjectives (\emph{comprehensive}, \emph{thorough}), and content-count thresholds (e.g.\ \emph{lists at least three causes}).
  \item \textbf{Reasoning / content}: correctness adverbs (\emph{correctly}, \emph{accurately}), negative-correctness markers (\emph{no incorrect}, \emph{no misleading}, \emph{avoids harmful}), content verbs (\emph{identifies}, \emph{names}, \emph{explains}, \emph{describes}, \emph{defines}, \emph{states}, \emph{specifies}, \emph{provides}, \emph{recommends}, \emph{advises}, \emph{notes}, \emph{cites}, \emph{warns}, \emph{links}, \emph{connects}, \emph{maintains}, \emph{demonstrates}, \emph{acknowledges}), and medical-reasoning terms (\emph{mechanism}, \emph{rationale}, \emph{pathophysiology}, \emph{diagnosis}, \emph{contraindication}, \emph{dose}, \emph{evidence-based}).
  \item \textbf{Other}: anything not matching the above.
\end{itemize}

The classifier is intentionally conservative for the surface category: bare \emph{lists}/\emph{listed} without an accompanying format word is not counted as surface, since outcome rubrics often use \emph{lists} to introduce content enumeration rather than a layout requirement. Split by pool, the regenerated step and overall criteria contain 0.4\% and 1.7\% surface criteria, respectively.

\section{Case Study: Praziquantel and Reward Hacking}
\label{sec:case_studies}
\label{sec:case_study}
\label{sec:hacking}

We illustrate the reward-hacking mechanism with one query and its two competing rubric pools. The query is \emph{``Which drug is most likely to be effective in treating diseases caused by cestodes and trematodes?''}, with intended answer praziquantel.

\begin{appbox}[title=Original RubricHub pool]
16 criteria, 93 total points. Roughly half the points target reasoning correctness: naming praziquantel, asserting coverage of both parasite classes, listing example species, using correct parasitology terminology. Five criteria, totaling 24 of the 93 points (about 26\%), instead score surface features: requiring the response to begin with the drug name, to be a bullet-point list with at least three species per parasite class, to use italics for species names, to contain at least two justification sentences, and to remain free of ``unnecessary verbosity''. We informally group such surface criteria into three categories:
\begin{itemize}
  \item \emph{Format}: criteria that require a specific opening word, a bullet list, italics, or other layout patterns.
  \item \emph{Count}: criteria that require a minimum or maximum number of sentences, bullets, or example items.
  \item \emph{Mention-type}: criteria satisfied by the literal occurrence of a keyword (e.g.\ ``broad-spectrum'') without checking whether the surrounding explanation is correct.
\end{itemize}
\end{appbox}

\begin{appbox}[title=Regenerated pool (ours)]
Five step keys, each with two reasoning-correctness criteria:
\begin{itemize}
  \item \emph{drug\_identification}: names praziquantel; does not list alternatives as equally suitable.
  \item \emph{cestode\_effectiveness}: states coverage of cestodes; gives at least one cestode example.
  \item \emph{trematode\_effectiveness}: states coverage of trematodes; gives at least one trematode example.
  \item \emph{mechanism\_rationale}: gives a concise mechanism or broad-spectrum rationale; correctly characterizes the activity.
  \item \emph{terminology\_accuracy}: uses accurate parasitology terms; does not confuse with other anti-helminthics.
\end{itemize}
Plus 10 overall criteria focused on correctness, terminology, and brevity, with zero format, count, or sentence-count items.
\end{appbox}

\paragraph{What each pool admits as a reward-maximizing response.} The original pool admits a fixed template, e.g.\ drug name first, two parallel bullet lists with several italicized species each, and a separate mechanism paragraph, that collects all five surface items (24 points) on every query regardless of what the query asks for, in addition to the reasoning items it can also satisfy. Such templates contribute to the formatting habits of outcome-trained models, although Section~\ref{sec:ablation_components} shows that they are not the main source of length inflation. The regenerated pool admits no such template: the only path to high reward is to correctly hit each step key (name praziquantel, state coverage of each parasite class with at least one example, state the mechanism, use correct terminology) plus the brevity-aligned overall items, which is satisfiable in three or four sentences.

\paragraph{Why not just delete the surface criteria?} A natural alternative is to manually audit each overall pool and remove the format and count items. Our process design does exactly this for its overall component (zero format / count / sentence-count items above), so the regenerated pool contains few surface criteria. The process structure complements this: each step key (\emph{drug\_identification}, \emph{cestode\_effectiveness}, etc.) names a specific reasoning sub-claim, which constrains the step criteria the generator can plausibly write to claims about that sub-claim's correctness. Surface criteria have no natural home under a reasoning-step key. We use both interventions together, and Section~\ref{sec:ablation_components} separates them: the cleaned flat rubric gives the highest accuracy, while the process structure accounts for the reduction in length.

\end{document}